\documentclass[pdflatex,iicol,sn-mathphys-num]{sn-jnl}

\usepackage{graphicx}%
\usepackage{multirow}%
\usepackage{amsmath,amssymb,amsfonts}%
\usepackage{amsthm}%
\usepackage{mathrsfs}%
\usepackage[title]{appendix}%
\usepackage{xcolor}%
\usepackage{textcomp}%
\usepackage{manyfoot}%
\usepackage{booktabs}%
\usepackage{algorithm}%
\usepackage{algorithmicx}%
\usepackage{algpseudocode}%
\usepackage{listings}%
\usepackage{float}
\usepackage{makecell}
\usepackage{subcaption}
\usepackage{placeins}
\let\orcidlogo\relax
\usepackage{orcidlink}
\hypersetup{hidelinks}

\theoremstyle{thmstyleone}%
\theoremstyle{thmstyletwo}%

\theoremstyle{thmstylethree}%

\begin{document}

\title[Article Title]{Module Map-Assisted Double Metric Learning for Graph Construction in Graph Neural Network-Based Particle Tracking}


\author*[1,2]{\fnm{Chikara} \sur{Oe} \orcidlink{0009-0006-4912-0961}}\email{oe.chikara.p8@dc.tohoku.ac.jp}

\author[1]{\fnm{Jay} \sur{Chan}}\email{jaychan@lbl.gov}

\author[1]{\fnm{Xiangyang} \sur{Ju}}\email{xju@lbl.gov}

\author[1]{\fnm{Paolo} \sur{Calafiura}}\email{pcalafiura@lbl.gov}

\affil[1]{\orgname{Lawrence Berkeley National Laboratory}, \orgaddress{\city{Berkeley}, \state{CA}, \country{USA}}}

\affil*[2]{\orgdiv{Department of Physics}, \orgname{Tohoku University}, \orgaddress{\city{Sendai}, \country{Japan}}}


\abstract{Graph neural network-based pipelines have emerged as a prominent approach for particle tracking at the High-Luminosity Large Hadron Collider. They typically consist of three stages: graph construction, edge classification, and graph segmentation. Two complementary approaches are used for graph construction. The Module Map approach constructs candidate edges using a lookup table of allowed module-to-module connections, followed by geometric cuts derived from simulation. It is computationally efficient because it relies on fast lookup operations and simple geometric cuts, but its edge selection can be limited by hand-crafted geometric features and criteria. In contrast, the Double Metric Learning (DML) approach uses a neural network trained on simulated data to embed detector hits into a learned latent space in which hits associated with the same particle trajectory are brought closer together. Candidate edges are constructed through nearest-neighbor search in this latent space. This trainable approach can capture the geometry of particle trajectories through learned latent representations of hits, but nearest-neighbor search is computationally expensive. We introduce a new edge-filtering method, the \emph{Latent Cut}, which exploits the latent geometry learned by the DML model, and develop a Module Map-assisted Double Metric Learning approach that leverages the efficient candidate edge generation of the Module Map and filters these edges with the Latent Cut. Evaluation on $t\bar{t}$ events from the ColliderML dataset shows that this approach achieves a graph construction efficiency comparable to that of the DML approach, while producing a much smaller graph and running substantially faster.}




\maketitle

\section{Introduction}
\label{sec:intro}

In collider experiments such as ATLAS at the Large Hadron Collider (LHC), charged-particle tracking plays an essential role in physics analyses by reconstructing particle trajectories to determine physical and kinematic properties of particles~\cite{ATLAS:2024vdo}. At the High-Luminosity Large Hadron Collider (HL-LHC), the average number of proton-proton ($pp$) collisions per bunch crossing, referred to as pileup, is expected to reach around 200~\cite{Apollinari:2284929}. The resulting high detector occupancy poses a major computational challenge, since conventional combinatorial track-finding algorithms~\cite{MANKEL1997169, TheCMSCollaboration_2014, RevModPhys.82.1419, ATLAS:2017kyn} do not scale well with pileup. To address this challenge, machine learning-based tracking approaches have been actively developed, such as graph neural networks (GNNs) based on edge classification (EC)~\cite{Farrell:2018cjr, refId0, Biscarat_2021, DeZoort:2021rbj, Caillou:2815578} or object condensation (OC)~\cite{Lieret:2023ydc, Lieret:2898594, EggNet}, and Transformers~\cite{md46-yqgd, Caron:2024cyo}.

Among them, GNN-based approaches have emerged as particularly promising, achieving competitive physics and computing performance, with the significant benefit of GPU acceleration~\cite{Farrell:2018cjr, refId0}. A typical EC-based pipeline consists of three stages: a graph is first constructed from detector hits (graph construction), each edge is then scored with a GNN (edge classification), and track candidates are finally obtained by segmenting the graph (graph segmentation)~\cite{refId0, Caillou:2815578}. Most GNN-based approaches, including both EC- and OC-based ones, require a graph to be constructed from the hit data before the GNN is applied. The graph construction stage is therefore crucial because it strongly affects both the tracking performance and the computational cost of the entire pipeline. An ideal graph should contain as many true edges, i.e.\ edges connecting consecutive hits left by the same particle, as possible, since true edges missed at this stage generally cannot be
recovered in the subsequent stages (although OC-based approaches have some ability to reconstruct tracks with missing edges~\cite{Lieret:2023ydc}). At the same time, the total number of edges in the graph, referred to as the graph size, should be kept small to reduce the computational cost of subsequent stages. These two requirements must be considered together, because more true edges can be included by enlarging the graph. In addition, the graph construction itself must be computationally efficient, both in terms of execution time and of its scaling with the number of detector hits, to cope with the HL-LHC conditions.

For the graph construction stage, two main approaches have been developed: the Module Map approach~\cite{Biscarat_2021, Caillou:2815578} and the Metric Learning approach~\cite{refId0, Caillou:2815578}. The latter has recently been further developed into the Double Metric Learning (DML) approach~\cite{ chan2026doublemetriclearningbuilding, ATL-PHYS-PUB-2025-046}. The Module Map is a data-driven, rule-based approach. This approach connects hits on all possible combinations of detector modules listed in a lookup table, called the Module Map, which is built from a high-statistics simulated sample. The resulting candidate edges are then filtered to reduce the graph size using geometric selection criteria derived from the distributions observed in the same simulated sample. These criteria are applied first to doublets (two hits connected by a candidate edge) and then to triplets (three hits connected by two consecutive candidate edges)~\cite{ATL-PHYS-PUB-2024-018}. By contrast, the DML approach is a machine learning-based, trainable approach. This approach uses a neural network, referred to as the DML model, to embed each hit into a latent space in which consecutive hits from the same particle trajectory are placed close to each other. A fixed-radius nearest neighbor (FRNN) search is then applied to connect hits within a given radius in the latent space. These two approaches are complementary. The former is computationally efficient because it relies on fast lookup operations and simple geometric cuts, but its edge selection is based on predefined, fixed geometric features and cut criteria. Such a hand-crafted selection can limit its physics performance. On the other hand, the latter learns latent features of hits that capture the geometry of true particle trajectories. However, its FRNN search is computationally expensive, particularly given the large number of hits recorded under the high-pileup conditions of the HL-LHC.

\begin{figure*}[!t]
    \centering
    \includegraphics[width=1.0\linewidth]{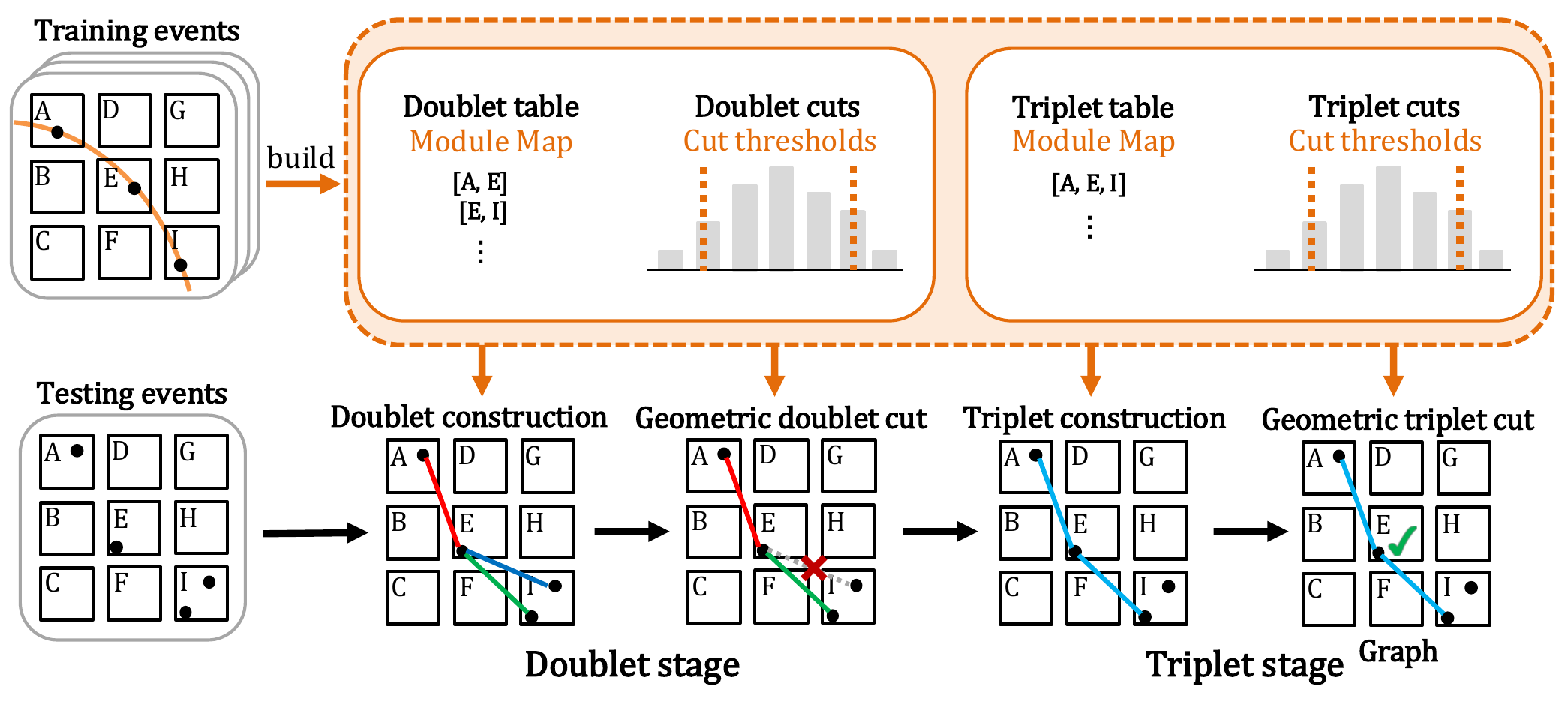}
    \caption{Schematic of the Module Map approach. The module doublets [A, E] and [E, I] and the module triplet [A, E, I] are recorded from a particle trajectory in training events. The doublet and triplet cut thresholds are derived from the distributions of geometric variables observed in the training events. At inference time, hit doublets are constructed using the doublet lookup table and filtered by the geometric doublet cuts. The remaining hit doublets are then combined into hit triplets using the triplet lookup table and filtered by the geometric triplet cuts}
    \label{fig:modulemap}
\end{figure*}

In this paper, we aim to integrate the two approaches to leverage their respective advantages and improve the physics performance and computational efficiency of the DML approach. To this end, we propose the Module Map-assisted Double Metric Learning approach, which incorporates the efficient candidate edge generation of the Module Map into the DML approach. A key component of this approach is a new edge-filtering method, the \emph{Latent Cut}, which filters candidate edges based on the distance between their two hits in the latent space learned by the DML model. By generating candidate edges with the Module Map and filtering them with the Latent Cut, our approach avoids the computationally expensive FRNN search while imposing an additional geometric constraint through module-to-module connections to reduce the graph size. In this work, we focus on graph construction at the doublet level, since the DML model learns pairwise relationships between hits. Extending the Latent Cut to the triplet selection is not straightforward and is left for future work. The proposed approach is implemented in the ACTS (A Common Tracking Software) framework~\cite{Ai:2021ghi}. We evaluate its performance on the ColliderML dataset~\cite{elitez2025collidermlreleaseopendatadetectorhighluminosity, daniel_murnane_2025} and demonstrate that, compared with the DML approach, it achieves a comparable graph construction efficiency while substantially reducing the graph size and the graph construction time.

The remainder of this paper is organized as follows. Sections~\ref{sec:modulemap} and \ref{sec:dml} describe the Module Map and DML approaches, respectively. Section~\ref{sec:method} introduces the Latent Cut and the Module Map-assisted DML approach. Section~\ref{sec:results} presents its physics and computational performance on the ColliderML dataset, and Section~\ref{sec:conclusion} concludes the paper.

\begin{figure*}[!t]
    \centering
    \includegraphics[width=1.0\linewidth]{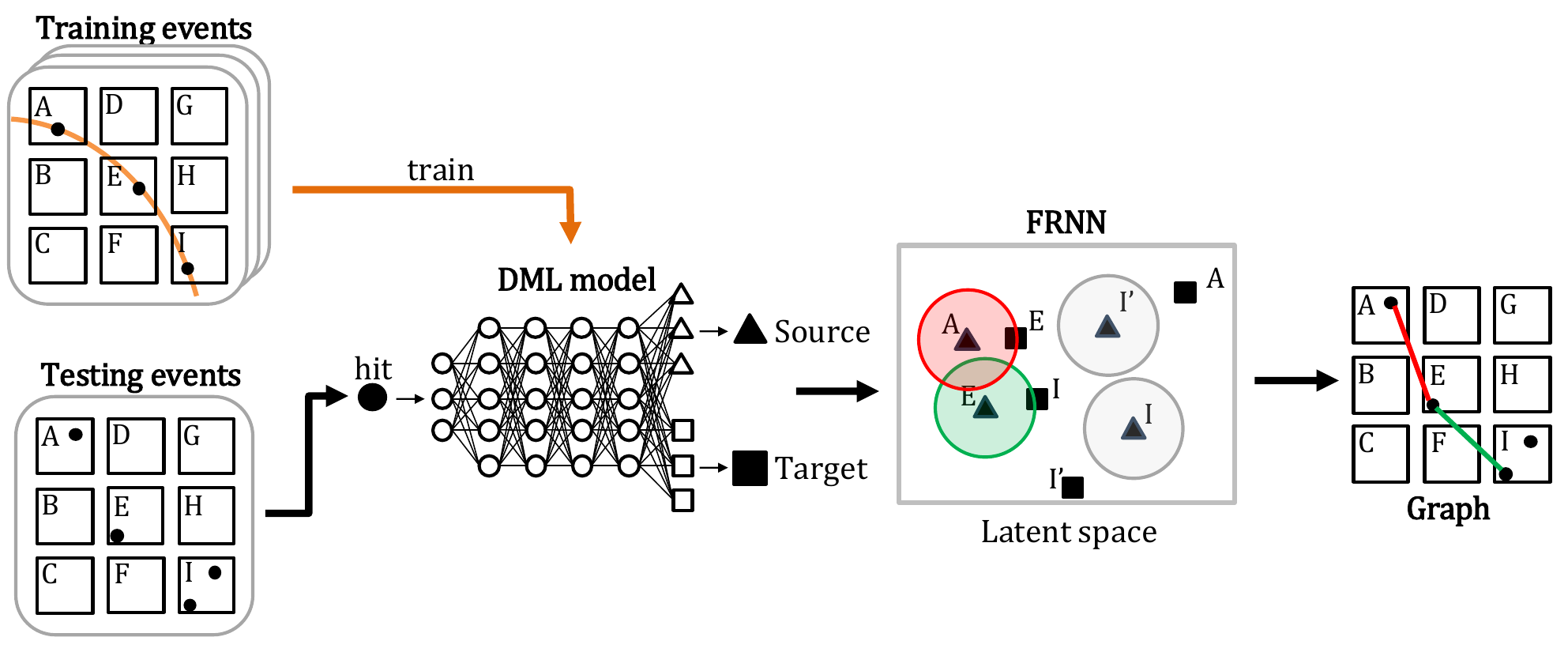}
    \caption{Schematic of the DML approach. The DML model is trained on the training events. At inference time, each hit in an event is mapped by the DML model to a source representation (triangle) and a target representation (square) in the latent space. An FRNN search connects $h_i$ to $h_j$ only if $|\vec{s}_{\theta}(h_i) - \vec{t}_{\theta}(h_j)| \leq r_{\mathrm{FRNN}}$, producing the graph}
    \label{fig:dml}
\end{figure*}

\section{The Module Map Approach}
\label{sec:modulemap}
The graph construction procedure of the Module Map approach is illustrated in Figure~\ref{fig:modulemap}. This approach first builds the Module Map from simulated training events. The Module Map consists of two lookup tables: a doublet table, which lists the combinations of two modules on which a simulated particle left two consecutive hits (module doublets), and a triplet table, which lists the combinations of three modules on which a simulated particle left three consecutive hits (module triplets). Because the Module Map alone yields a large number of candidate edges, geometric cuts are applied to reduce the number of edges. For each module doublet and triplet, the filtering thresholds are derived from the distributions of geometric variables observed in the same simulated sample, for example as their minimum and maximum values or as their mean $\pm$ RMS.

The standard Module Map approach proceeds as follows:

\begin{enumerate}
    \item Construct hit doublets using the doublet lookup table.
    \item Filter the doublets according to the geometric doublet selection criteria.
    \item Construct hit triplets from the remaining doublets using the triplet lookup table.
    \item Filter the triplets according to the geometric triplet selection criteria.
\end{enumerate}

The edges contained in the remaining hit triplets form the final graph.

The main advantage of this approach is its computational efficiency, as candidate edges are generated via fast lookups and filtered by simple geometric cuts. However, the performance of geometric cuts depends on the heuristic choice of geometric variables and the criteria used to determine their filtering thresholds.

\begin{figure*}[t]
    \centering
    \includegraphics[width=1.0\linewidth]{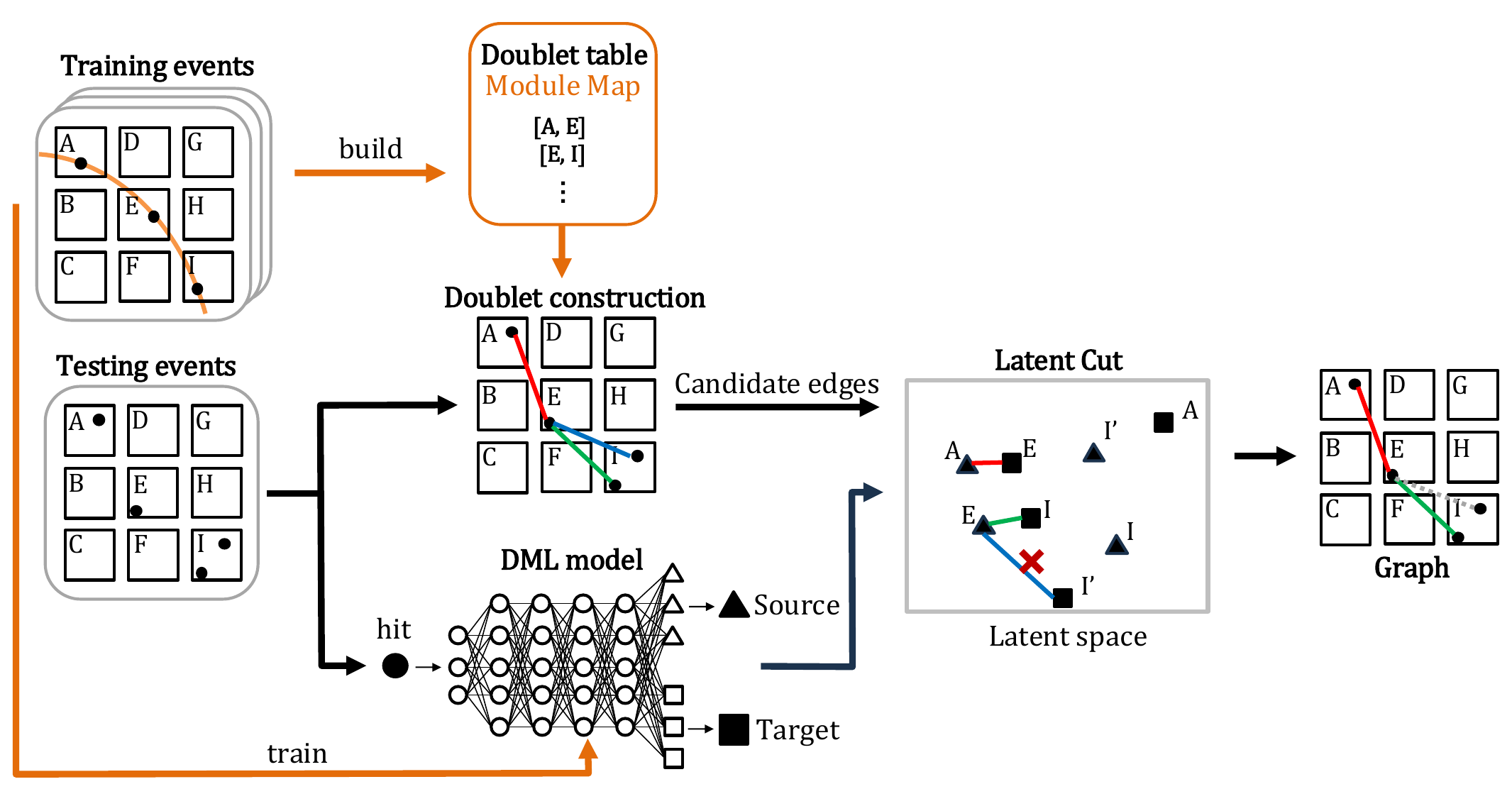}
    \caption{Schematic of the Module Map-assisted DML approach. The doublet lookup table is built and the DML model is trained using the training events. At inference time, hit doublets are constructed using the doublet lookup table, while the DML model maps each hit to a source representation (triangle) and a target representation (square). The Latent Cut retains a hit doublet $h_i \to h_j$ only if $|\vec{s}_{\theta}(h_i) - \vec{t}_{\theta}(h_j)| \leq r_{\mathrm{LC}}$, producing the final graph}
    \label{fig:mmdml}
\end{figure*}

\section{The Double Metric Learning Approach}
\label{sec:dml}
The procedure of the DML approach is illustrated in Figure~\ref{fig:dml}. In this approach, a fully connected multilayer perceptron (MLP) is trained to map each hit to latent representations, such that hits connected by true edges (edges that connect consecutive hits left by the same target particle) are embedded close to each other in the latent space. 
In the simple Metric Learning approach~\cite{refId0, Caillou:2815578, chan2026doublemetriclearningbuilding}, each hit is mapped to a single point in the latent space. Minimizing the distance between consecutive hits therefore also reduces the distance between non-consecutive hits of the same particle through the triangle inequality, which conflicts with the objective of separating false pairs. To avoid this conflict, the MLP in DML has two output layers that produce two distinct representations for each input hit $h_i$: a source representation $\vec{s}_{\theta}(h_i)$ and a target representation $\vec{t}_{\theta}(h_i)$, where $\theta$ denotes the trainable parameters of the neural network~\cite{chan2026doublemetriclearningbuilding}. The model is trained by minimizing the sum of all pairwise hinge losses $\ell$ defined in Eq.~(\ref{eq:loss}), each computed for an ordered hit pair $h_i \to h_j$ from the distance between the source representation of $h_i$ and the target representation of $h_j$.

\begin{equation}
    \label{eq:loss}
    \begin{aligned}
        &\ell(h_i \to h_j) \\
        &=
        \begin{cases}
           |\vec{s}_{\theta}(h_i) - \vec{t}_{\theta}(h_j)|^2,
           & \text{true pair}, \\[6pt]
           \max\left(0, d^2 - |\vec{s}_{\theta}(h_i) - \vec{t}_{\theta}(h_j)|^2\right),
           & \text{otherwise}.
        \end{cases}
    \end{aligned}
\end{equation}

Here, $d$ is a margin hyperparameter. This loss function aims to minimize the distance between hits in true pairs and prevent false pairs from being embedded closer than the distance $d$. An FRNN search then connects $h_i$ to $h_j$ if $|\vec{s}_{\theta}(h_i) - \vec{t}_{\theta}(h_j)| \leq r_{\mathrm{FRNN}}$, where $r_{\mathrm{FRNN}}$ is the search radius.

This machine learning-based approach can learn relevant latent features from the geometric variables of each hit and capture the geometry of true tracks through its trainable parameters. On the other hand, the computational cost of the FRNN search increases with the number of hits. This becomes particularly challenging under the high-pileup environments of the future HL-LHC, where hundreds of thousands of hits are recorded per event. It is worth noting that an additional MLP-based edge filtering stage is often applied after nearest-neighbor graph construction to reduce the graph size~\cite{refId0}.

\section{The Module Map-Assisted Double Metric Learning}
\label{sec:method}

To combine the strengths of both existing approaches and to improve the DML approach in terms of both physics performance and computational efficiency, we propose a new edge-filtering method, the \emph{Latent Cut}, which exploits the learned latent space of the DML model, and develop the Module Map-assisted Double Metric Learning approach based on it. The procedure of this approach is illustrated in Figure~\ref{fig:mmdml}. In the conventional DML approach, edges are constructed through FRNN search in the latent space, whereas this hybrid approach first constructs candidate edges using the doublet table of the Module Map to leverage its computational efficiency. These candidate edges are then filtered with the Latent Cut based on their latent-space distances. The remaining hit doublets form the final graph, and the triplet-level selection is not applied in this work. This prior generation of candidate edges using the Module Map also aims to impose an additional geometric constraint on each edge to reduce the graph size, thereby improving physics performance. 

The Module Map-assisted DML approach proceeds as follows:

\begin{enumerate}
    \item For each hit $h_i$, compute its source representation $\vec{s}_{\theta}(h_i)$ and target representation $\vec{t}_{\theta}(h_i)$ using the DML model.
    \item Construct candidate hit doublets using the doublet lookup table.
    \item Filter the doublets with the Latent Cut, retaining each hit
  doublet $h_i \to h_j$ only if
  $|\vec{s}_{\theta}(h_i) - \vec{t}_{\theta}(h_j)| \leq r_{\mathrm{LC}}$, where $r_{\mathrm{LC}}$ is the filtering threshold.
\end{enumerate}

The Latent Cut thus uses the same latent-space distance
$|\vec{s}_{\theta}(h_i) - \vec{t}_{\theta}(h_j)|$ as the FRNN search, but evaluates it only for the candidate edges provided by the Module Map, which avoids the nearest-neighbor search.

\section{Graph Construction Performance on the ColliderML Dataset}
\label{sec:results}

\subsection{Experimental Setup}

We implement the proposed method in the ACTS framework~\cite{Ai:2021ghi} and evaluate its performance against the Module Map and DML approaches using the ColliderML dataset~\cite{elitez2025collidermlreleaseopendatadetectorhighluminosity, daniel_murnane_2025}. This open dataset consists of simulated proton-proton collisions at HL-LHC conditions with the OpenDataDetector (ODD) geometry. Our Module Map is constructed from 8,000 $t\bar{t}$ events with a pileup of $\langle \mu \rangle = 200$ using the ModuleMapGraph library~\cite{collard_2026_20154897}, and the DML model is trained on the same 8,000 $t\bar{t}$ events with the margin hyperparameter $d = 0.1$. 
The DML model consists of four hidden layers with 1,024 nodes each, using $\tanh$ as the activation function. It takes the cylindrical coordinates $(r, \phi, z)$ of each hit in the detector as input, with the $z$ axis along the beam, and maps each hit into 12-dimensional source and target representations. The FRNN search is performed with a GPU implementation~\cite{frnn}, and both the FRNN radius $r_{\mathrm{FRNN}}$ and the Latent Cut threshold $r_{\mathrm{LC}}$ are set to $0.11$.\footnote{The value of $r$ was chosen such that the constructed graph contains $\mathcal{O}(10^6)$ edges per event.} All methods are evaluated\footnote{We train the DML model and build the Module Map with electrons excluded from the true tracks, but include them as true tracks during the evaluation to fairly compare the physics performance across physics processes, including $Z \to ee$. We checked that including electron tracks lowers the graph construction efficiency by less than 0.05 percentage points for all methods on 1,000 $t\bar{t}$ testing events.} at $\langle \mu \rangle = 200$ on independent $t\bar{t}$ testing events, as well as on $Z \to \mu\mu$ and $Z \to ee$ events to study the dependence of the performance on the physics process.

\begin{table*}[t]
    \centering
    \caption{Graph size and graph construction efficiency of the four methods. $\epsilon_{\mathrm{test}}$ and $\epsilon_{\mathrm{train}}$ denote the efficiencies evaluated on the testing events and on the training events, respectively. All methods are evaluated on 1,000 testing events and 1,000 training events, and the DML model is run in FP32 precision.}
    \begin{tabular*}{\textwidth}{@{\extracolsep{\fill}}lccc@{}}
        \toprule
        Method & Mean Graph Size & Total Efficiency ($\epsilon_{\mathrm{test}}$) [\%] & $\epsilon_{\mathrm{test}} - \epsilon_{\mathrm{train}} $ [\%]\\
        \midrule
        Module Map without triplet & $(4.32 \pm 0.93)\times 10^{6}$ & 99.05 & $-0.313$ \\
        Module Map with triplet & $(1.41 \pm 0.37)\times 10^{6}$ & 98.26 & $-0.508$ \\
        Module Map-assisted DML & $(4.79 \pm 1.02)\times 10^{6}$ & 99.49 & $-0.019$ \\
        Double Metric Learning & $(6.12 \pm 1.31)\times 10^{6}$ & 99.56 & $-0.006$ \\
        \bottomrule
    \end{tabular*}%
    \label{tab:graph_comparison}
\end{table*}

\begin{figure*}[t]
    \centering
    \begin{subfigure}{0.49\linewidth}
        \centering
        \includegraphics[width=\linewidth]{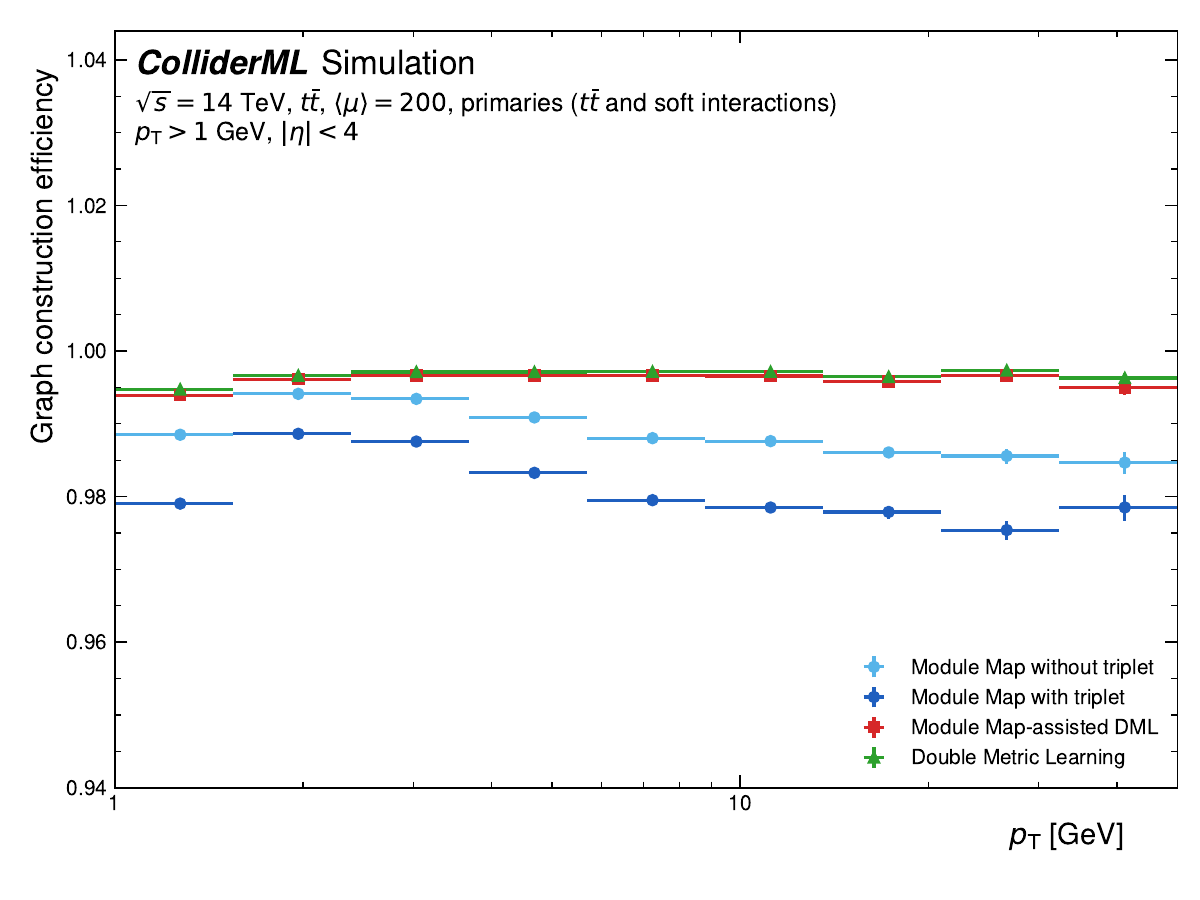}
        \caption{Graph construction efficiency vs $p_{\mathrm{T}}$}
        \label{fig:eff_methods_pt}
    \end{subfigure}
    \hfill
    \begin{subfigure}{0.49\linewidth}
        \centering
        \includegraphics[width=\linewidth]{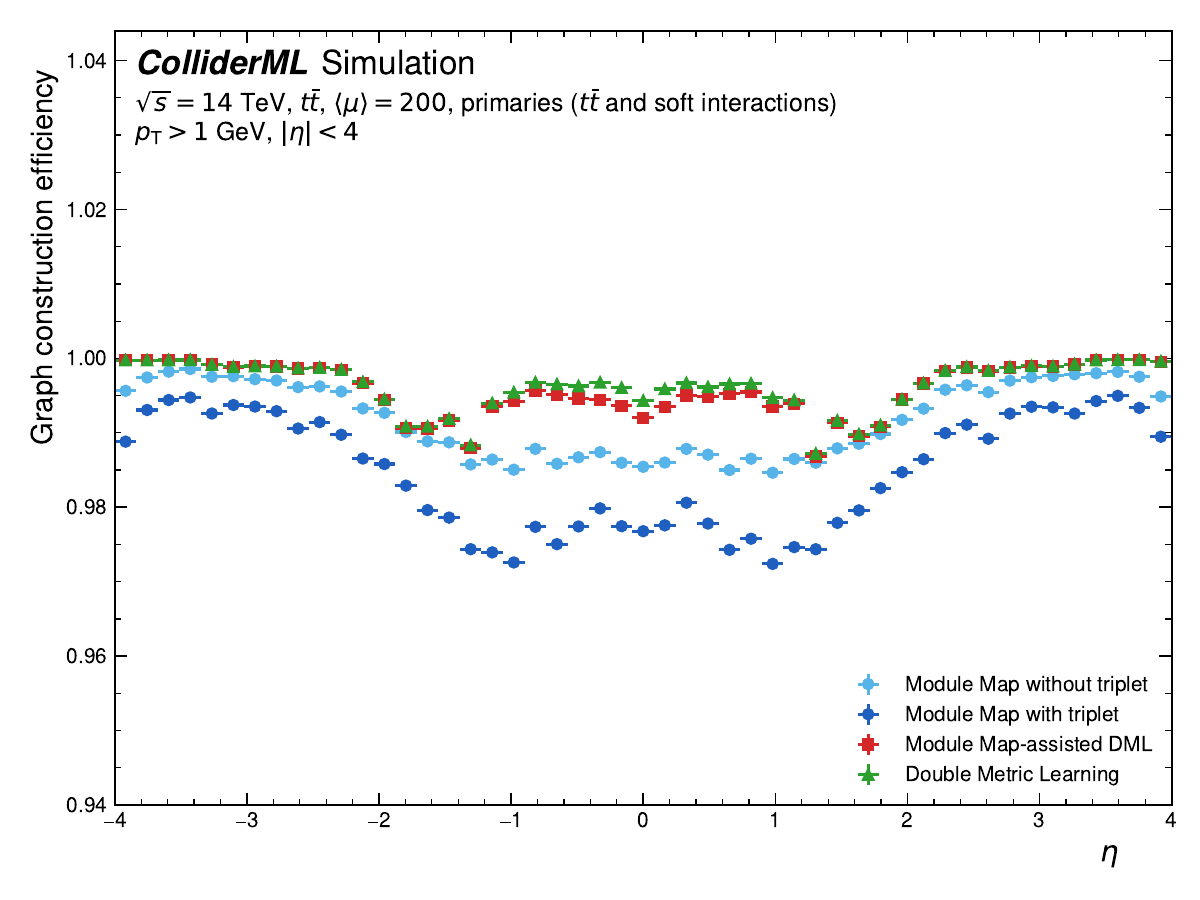}
        \caption{Graph construction efficiency vs $\eta$}
        \label{fig:eff_methods_eta}
    \end{subfigure}
    \caption{Graph construction efficiency as a function of (a) the transverse momentum
    $p_{\mathrm{T}}$ and (b) the pseudorapidity $\eta$, comparing the four
    methods. The results are evaluated on 1,000 $t\bar{t}$ testing events}
    \label{fig:eff_methods}
\end{figure*}

We compare four methods: Module Map without triplet, Module Map with triplet, Module Map-assisted DML, and Double Metric Learning. Module Map without triplet and Module Map with triplet denote the Module Map approach with geometric cuts
based on the mean $\pm$ RMS of each geometric variable, applied only at the doublet level and at both the doublet and triplet levels, respectively. Module Map with triplet corresponds to the standard Module Map approach, whereas Module Map without triplet provides a direct comparison with Module Map-assisted DML, since both apply selections only at the doublet level. In our evaluation, all graphs are treated as undirected, i.e., $h_i \to h_j$ and $h_j \to h_i$ are counted as one edge. In the DML approach, the additional filtering stage is not applied.

\begin{figure*}[t]
    \centering
    \includegraphics[width=0.7\linewidth]{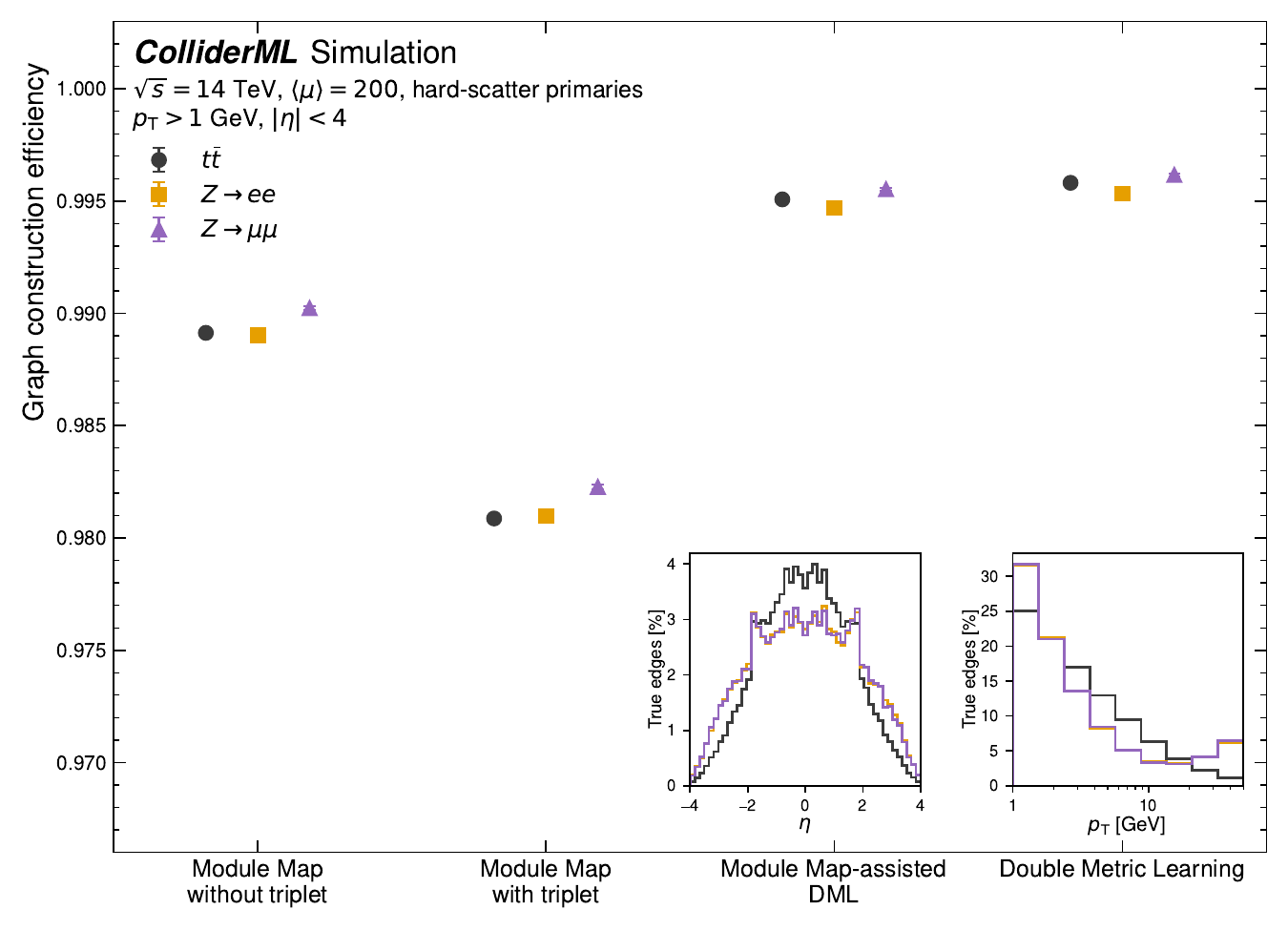}
    \caption{Graph construction efficiency of the four methods evaluated on 10k $t\bar{t}$, $Z \to \mu\mu$, and $Z \to ee$ testing events, considering only particles originating from hard-scatter collisions. The inset histograms show the pseudorapidity $\eta$ (left) and transverse momentum $p_{\mathrm{T}}$ (right) distributions of true edges for each physics process}
    \label{fig:eff_methods_processes}
\end{figure*}

\subsection{Physics Performance}

The physics performance is evaluated by the graph construction efficiency $\epsilon$, defined as the fraction of true edges that are retained in the constructed graph: 

\begin{equation}
    \epsilon = \frac{N^{\mathrm{graph}}_{\mathrm{true}}}{N_{\mathrm{true}}},
\end{equation}

where $N^{\mathrm{graph}}_{\mathrm{true}}$ is the number of true edges in the constructed graph and $N_{\mathrm{true}}$ is the total number of true edges. We also report the graph size, defined as the number of edges in the constructed graph. As discussed in Section~\ref{sec:intro}, an ideal graph construction achieves an efficiency close to 100\% while keeping the graph size small. Throughout this section, the DML model is run in its default FP32 precision.

The main results are summarized in Table~\ref{tab:graph_comparison}. Compared with Double Metric Learning, the proposed method achieves a comparable graph construction efficiency while reducing the graph size by approximately 22\%. This substantial reduction is achieved with an efficiency loss of only 0.07 percentage points, indicating that the removed edges are predominantly fake edges. Compared with Module Map without triplet, the proposed method achieves a higher graph construction efficiency while keeping a comparable graph size. Module Map-assisted DML also exhibits less overfitting to the training events than the conventional Module Map approaches: its efficiency decreases by only 0.019 percentage points, close to the 0.006 percentage points observed for DML, whereas the efficiency decreases by 0.313 and 0.508 percentage points for Module Map without and with triplet, respectively. Since Module Map-assisted DML generates candidate edges in the same way as Module Map without triplet, this improvement over Module Map without triplet arises from replacing the fixed geometric cuts with the learned Latent Cut.

To better understand the performance of the various graph construction approaches, Figure~\ref{fig:eff_methods} shows the graph construction efficiency as a function of the transverse momentum $p_{\mathrm{T}}$ and the pseudorapidity $\eta$. The
transverse momentum $p_{\mathrm{T}}$ is defined as the component of a particle's momentum perpendicular to the beam axis, and the pseudorapidity is defined as $\eta = -\ln\tan(\theta/2)$, where $\theta$ is the polar angle measured from the beam axis. Module Map-assisted DML (red) achieves an efficiency comparable to that of Double Metric Learning (green) over the entire ranges of $p_{\mathrm{T}}$ and $\eta$. In particular, the proposed approach exhibits higher efficiency than the conventional Module Map approaches in both high-$p_{\mathrm{T}}$ and central $\eta$ regions.

\begin{table*}[t]
\centering
\caption{Comparison of numerical precision settings for the DML model in Module Map-assisted DML. FP16 hidden denotes the mixed-precision setting in which the first layer, including both the linear transformation and the $\tanh$ activation, is computed in FP32, and the subsequent layers are computed in FP16. All precision settings are evaluated on a single NVIDIA A100 GPU using 200 testing events.}
\begin{tabular*}{\textwidth}{@{\extracolsep{\fill}}lccc@{}}
\toprule
Precision & DML Inference Time [ms] & Mean Graph Size & Total Efficiency [\%] \\
\midrule
FP32
& 93.17 & $(4.797 \pm 1.097)\times 10^6$ & 99.50 \\
FP16 hidden
& 12.58 & $(4.792 \pm 1.096)\times 10^6$ & 99.49 \\
FP16
& 11.04 & $(4.781 \pm 1.093)\times 10^6$ & 99.46 \\
\bottomrule
\end{tabular*}%
\label{tab:driver_precision}
\end{table*}

\begin{table*}[t]
    \centering
    \caption{Graph construction time per event for each method. The DML model
    is run in the FP16 hidden precision setting. All methods are run on a single
    NVIDIA A100 GPU, and the results are averaged over 1,000 $t\bar{t}$ test
    events.}
    \resizebox{\textwidth}{!}{%
    \begin{tabular*}{\textwidth}{@{\extracolsep{\fill}}lccc@{}}
        \toprule
        Method & DML Inference [ms] & Edge Construction [ms] & Total [ms] \\
        \midrule
        Module Map without triplet & --    & 2.07  & 2.07   \\
        Module Map with triplet    & --    & 6.61  & 6.61   \\
        Module Map-assisted DML    & 12.58 & 1.42  & 14.00  \\
        Double Metric Learning     & 12.40 & 94.00 & 106.40 \\
        \bottomrule
    \end{tabular*}%
    }
    \label{tab:timing_comparison}
\end{table*}

\begin{figure*}[t]
    \centering
    \includegraphics[width=0.7\linewidth]{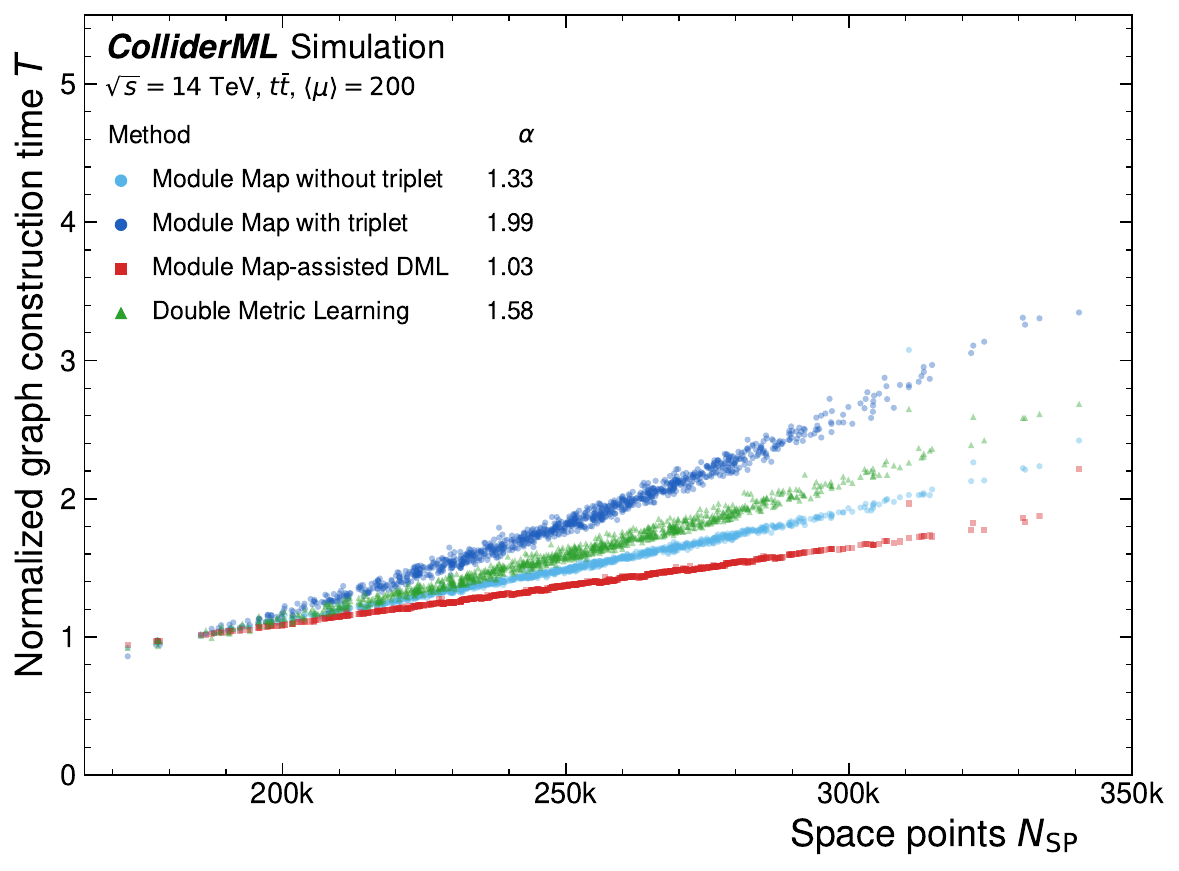}
    \caption{Graph construction time per event as a function of the number of space points $N_{\mathrm{SP}}$. For each method, the time is normalized by the average runtime of events with $N_{\mathrm{SP}} < 190\mathrm{k}$. The scaling exponent $\alpha$ in $T \propto N_{\mathrm{SP}}^\alpha$ is obtained by a linear least-squares fit of $\log T$ against $\log N_{\mathrm{SP}}$. All methods are run on a single NVIDIA A100 GPU and evaluated on 1,000 testing events}
    \label{fig:scaling}
\end{figure*}

To validate the graph construction efficiency for physics processes different from the $t\bar{t}$ process, we evaluate the four methods for hard-scatter collisions on 10k $t\bar{t}$, $Z \to \mu\mu$, and $Z \to ee$ events (Figure~\ref{fig:eff_methods_processes}). Although there are no major differences between the methods in terms of generalization to different physics processes, the consistent performance of our method across $p_{\mathrm{T}}$ and $\eta$ may contribute to its robustness against the different kinematic distributions arising from each physics process. In fact, the Module Map approaches show a larger performance gap between $t\bar{t}$ and $Z \to \mu\mu$ than the DML-based approaches. This may be partly explained by the difference in their $\eta$ distributions, as $t\bar{t}$ has a larger fraction of true edges in the central $\eta$ region, where the Module Map approaches perform less well. The lower efficiency for $Z \to ee$ compared to $Z \to \mu\mu$ can be attributed to the difficulties in tracking electrons.

\subsection{Computational Efficiency}

To evaluate the computing performance, we measure the total graph construction time per event, which consists of the DML inference, required only for Double Metric Learning and Module Map-assisted DML, and the edge construction,
which includes candidate edge generation with the Module Map or FRNN search, edge filtering where applicable, and edge feature construction. All measurements are performed on a single NVIDIA A100 40GB GPU, and the first event is excluded from the timing measurement as a warm-up run. For this evaluation, the DML model is run in mixed precision, in which the first layer uses FP32 and the subsequent layers use FP16, hereafter referred to as FP16 hidden. This reduces the inference time while preserving the graph construction efficiency obtained with full FP32 precision (Table~\ref{tab:driver_precision}). The subsequent processing after DML inference is performed in the default FP32 precision.

Table~\ref{tab:timing_comparison} compares the graph construction time per event among the methods. Module Map-assisted DML reduces the total graph construction time from
106.40~ms to 14.00~ms compared with Double Metric Learning, because it avoids the expensive FRNN search in the edge construction. It also runs in approximately twice the time of the Module Map with triplet.

We also investigate how the total graph construction time of each method scales with the number of space points $N_{\mathrm{SP}}$, i.e., the number of detector hits per event
(Figure~\ref{fig:scaling}). The scaling is quantified by fitting a power law, $T \propto N_{\mathrm{SP}}^{\alpha}$, where $T$ is the graph construction time per event and $\alpha$ is the scaling exponent. The fit is performed over the range of $N_{\mathrm{SP}}$ covered by the
testing events, approximately $1.7 \times 10^5$ to $3.4 \times 10^5$, and the resulting exponents hold within this range. The scaling exponent of each method is determined by how its individual components scale with $N_{\mathrm{SP}}$ and by the fraction of the total time that each component accounts for. Module Map-assisted DML shows the smallest scaling exponent, $\alpha = 1.03$, because its total time is dominated by the DML inference, which scales linearly with $N_{\mathrm{SP}}$ since the MLP is applied independently to each hit. For Module Map without triplet ($\alpha = 1.33$), the number of possible doublets scales quadratically with $N_{\mathrm{SP}}$. Module Map with triplet ($\alpha = 1.99$) additionally includes the triplet stage, in which the number of possible triplets scales cubically with $N_{\mathrm{SP}}$. Double Metric Learning ($\alpha = 1.58$) combines the linearly scaling DML inference with the FRNN search, which accounts for most of its graph construction time.

\section{Conclusion}
\label{sec:conclusion}

GNN-based particle tracking pipelines have been studied as a promising approach to address the high detector occupancy expected at the HL-LHC. The graph construction stage, the first stage of the pipeline, plays an important role because it largely determines the final tracking performance. The two existing graph construction approaches offer distinct advantages. The Module Map approach constructs edges efficiently through fast lookup operations on module connections, but its physics performance can be limited by its predefined, fixed geometric edge filtering. The DML approach, on the other hand, can capture the geometry of particle trajectories through learned latent features of hits, but its FRNN-based edge construction is expensive. To address these limitations, we introduced the Latent Cut, a new edge-filtering method based on the DML model, and developed the Module Map-assisted DML approach, which effectively combines the two existing approaches. 

Evaluation on simulated $t\bar{t}$ events at $\langle\mu\rangle = 200$ from the ColliderML dataset shows that our method achieves a graph construction efficiency comparable to that of the DML approach while significantly reducing the graph size. Owing to the Latent Cut, our method achieves high efficiency across a broad kinematic range, including the high-$p_{\mathrm{T}}$ and central $\eta$ regions, where the conventional Module Map approach exhibits lower efficiency. This may contribute to the robustness of our method to different physics processes with different kinematic distributions. In particular, achieving high efficiency for high-$p_T$ tracks is valuable for HL-LHC physics analyses. In addition, it runs significantly faster than the DML approach while maintaining its physics performance. The proposed method therefore achieves both high physics performance and computational efficiency. We also showed that its graph construction time scales approximately linearly with the number of detector hits.

Although our method runs at a speed comparable to the standard Module Map approach, it could be further accelerated by optimizing DML inference, for example by pruning the model or training a smaller network, as the additional time comes from DML inference. The fact that the FP16 hidden setting reduces the DML inference time while maintaining nearly the same graph construction efficiency as the FP32 setting motivates further investigation of how physics performance and computing performance change when the model is quantized to FP8, FP4, and INT8. We also note that the FRNN search itself can be accelerated~\cite{ju_2026_23048938}. In this work, the Latent Cut is applied only to the doublet selection, but it could also be extended to the triplet selection by training a new metric learning model. Future work will also focus on running the subsequent steps of the tracking pipeline on graphs built with our new graph construction method and evaluating the final tracking performance in terms of tracking efficiency, fake track rates, and track parameter resolution.

Finally, although Module Map-assisted DML was developed for particle tracking, it could be applied to other fields where searching for relevant data points among a large number of candidates is required but connection maps can be constructed in advance based on certain constraints. 
\backmatter

\bmhead{Acknowledgements}

This work was supported by the U.S. Department of Energy, Office of Science, Office of High Energy Physics, High Energy Physics Center for Computational Excellence (HEP-CCE) at Lawrence Berkeley National Laboratory under B\&R KA2401045. We acknowledge the use of artificial intelligence tools for coding and language editing.

\section*{Declarations}

\bmhead{Data Availability Statement}

The datasets used in this study are available at Hugging Face~\cite{daniel_murnane_2025}.

\bmhead{Code Availability Statement}

Code will be made available on reasonable request.

\bmhead{Competing Interests}

The authors declare no competing interests.




\end{document}